\documentclass[11pt]{article}

\usepackage[preprint]{acl}

\usepackage{times}
\usepackage{latexsym}
\usepackage{amsmath}
\usepackage{amssymb}
\usepackage{booktabs}
\usepackage{multirow}

\usepackage{adjustbox}
\usepackage{placeins}
\usepackage{tabularx}
\usepackage{float}

\usepackage[T1]{fontenc}
\usepackage[utf8]{inputenc}

\usepackage{microtype}

\usepackage{inconsolata}

\usepackage{graphicx}

\title{Highly Efficient Cache-Compliant Sequence Labelling Using \\Parallel Decision Probes}

\author{
 \textbf{Rishi Ravikumar} \and
 \textbf{Riza Batista-Navarro}
\\
 Department of Computer Science, University of Manchester, United Kingdom
\\
 \small{
   \texttt{\{rishi.ravikumar, riza.batista\}@manchester.ac.uk}
 }
}

\begin{document}
\maketitle
\begin{abstract}
We propose a highly efficient method for sequence labelling with decoder LLMs. Inspired by System-1 decision models, it uses independent probes to decide a label for each token in parallel, directly on the KV cache. It labels text up to $63\times$ faster and trains up to $2.8\times$ faster, while matching or exceeding the accuracy of fine-tuned LLM baselines across four open-weight models and three benchmarks. Probe independence also enables early exit and training subsampling for further efficiency gains, as well as selective labelling, streaming and corrective labelling, making the method well-suited to LLM applications, including agents, where labelling must keep pace with generation at low latency and cost.
\end{abstract}

\section{Introduction}

Sequence labelling has become increasingly relevant across industries. Beyond just underpinning information extraction (IE), sequence labelling provides the fundamental and powerful ability to make a decision at the token level. The need for sequence labelling is amplified by the accelerating proliferation of LLM applications, including agents, that use such systems for critical tasks like redaction of sensitive information \citep{debourcy2026modelcardopenaiprivacy}, performing safety checks and enforcing guardrails in real time \citep{zhao2025qwen3guardtechnicalreport}, hallucination detection in RAG pipelines \citep{kovács2025lettucedetecthallucinationdetectionframework} and information extraction for condensing large pools of unstructured data \citep{zhang-etal-2025-survey}. Importantly, the scale at which these applications operate makes efficiency of such systems a major concern both for offline and real-time (`streaming') labelling, where latency and compute budgets are constrained.

Generative formulations of sequence labelling using decoder LLMs dominate the field, particularly for IE \citep{zhang-etal-2025-survey}, due to the capability brought about by their size and pre-training. However, autoregressive decoding makes them inefficient, with cost and latency that grow with an output length unknown in advance.
They are also ill-suited for streaming and agentic workflows, where tokens must be labelled in real time as they are generated. Moreover, because labels are produced as free-form text, predictions lack an inherent one-to-one correspondence with input tokens, requiring error-prone post-hoc matching and lacking well-defined per-label confidence scores.
Finally, where labelling requires fine-tuning, it integrates poorly with workflows that rely on the base model or other adapters, as the context must be re-encoded, although techniques such as aLoRA \citep{DBLP:journals/corr/abs-2504-12397} can alleviate this.

Discriminative variants, including encoder models and decoder LLMs with token-level prediction heads, are a capable alternative. However, encoder models are, due to bidirectional attention, incompatible with KV caching and unsuitable for streaming and agentic workflows with growing contexts, where text must be re-encoded after every new token. In LLM applications driven by a decoder, they run as a second model, adding memory and serving overhead.
They also typically have much shorter context windows and tend to be less capable than decoder models \citep{kukic-etal-2026-sequence, li2023labelsupervisedllamafinetuning}.
Decoder-based discriminative methods avoid some of these issues but can substantially underperform because each token is labelled without right-side context \citep{li2023labelsupervisedllamafinetuning}. Workarounds such as repeating the input and labelling the second copy \citep{kukic-etal-2026-sequence} restore full context but double the sequence length, which is costly given quadratic attention and halves the longest input that fits in the context window. As proposed, they also offer little scope for labelling tokens selectively and are impractical for streaming.

Taking inspiration from System-1 decision models, such as Jev \citep{jev} and its open-source alternatives, we propose a method for sequence labelling that uses independent probes to decide a label for each token. Our method, referred to in this paper as \textbf{PDP} (`parallel decision probes'), is built upon a decoder LLM backbone and operates directly on its KV cache, with the probes attending to the \textit{full available context} but not to each other, without reducing the usable context window. Because every probe is an independent decision, all probes can run in parallel, and any probe can exit early at an intermediate layer, once its prediction confidence surpasses a predefined threshold, without affecting the others. The independence also makes the method well-suited to real-time labelling and allows for selective and corrective labelling of tokens. Finally, independent probes can be subsampled during training, avoiding computation for the omitted ones and thereby making fine-tuning more efficient.

We evaluate PDP on four open-weight LLMs and three sequence labelling benchmarks.
In these experiments, PDP matches or exceeds the accuracy of fine-tuned LLM baselines while labelling text $8$-$63\times$ faster and training up to $2.8\times$ faster. Training can be accelerated by a further $1.3\times$ by reusing a pre-computed cache or a further $1.8\times$ by training on a subset of probes (without loss of accuracy). With early exit, which further reduces inference cost, probes use $3$-$10\times$ fewer layers. Finally, the method also supports streaming, with delayed or corrective labelling retaining most of the accuracy of full-context labelling.

Our contributions are as follows: (1) we formulate sequence labelling as a System-1 decision and introduce PDP; (2) we provide a controlled comparison against fine-tuned baselines in both accuracy and efficiency; and (3) we characterise the capabilities that follow from probe independence.

\section{Related Work}

\paragraph{Sequence Labelling.}
Decoder LLMs are widely applied to sequence labelling and information extraction by framing them as a generation task 
\citep{
zhang-etal-2025-survey, josifoski-etal-2022-genie,lu-etal-2022-unified, ravikumar-etal-2026-lost, wang2023instructuiemultitaskinstructiontuning, DBLP:conf/iclr/Zhou00CP24, sainz2024gollie,wang-etal-2025-gpt}, with fine-tuned models achieving competitive accuracy \citep{dukić2025supervisedincontextfinetuninggenerative}. 
Methods such as \citet{wang2026directdirectdecodingefficient} have reduced inference overhead by generating within prefilled templates, whereas \citet{3737916.3741659, Glavas2025} decode multiple mentions and fields in parallel. In contrast, PDP entirely avoids autoregressive generation and predicts a label directly for each word in parallel.

Discriminative sequence labelling typically combines bidirectional encoders \citep{devlin-etal-2019-bert,warner-etal-2025-smarter} with token classification heads and CRF layers, or uses span matching to support zero-shot labelling \citep{zaratiana-etal-2024-gliner}. Attaching classification heads to decoder LLMs \citep{li2023labelsupervisedllamafinetuning} leaves each token without right-side context due to causal masking. Workarounds either relax the causal mask to enable bidirectional attention \citep{behnamghader2024llm2veclargelanguagemodels,dukic-snajder-2024-looking,yano-takamura-2026-treating,debourcy2026modelcardopenaiprivacy}, altering base representations and breaking KV-cache compatibility, or duplicate the input so the second copy attends to the full sequence \citep{DBLP:conf/iclr/SpringerKFNR25,xu-etal-2024-reading,kukic-etal-2026-sequence,ewais-etal-2026-just}, doubling sequence length and halving effective context capacity. PDP attends to the full available context and preserves both the unaltered KV cache and the entire context width.

\paragraph{Decision Models and Position-Aware Probes.}
System-1 decision models, such as Jev and its open-source alternatives, select among predefined options via a single readout at the end of the sequence without generating free-form text \citep{jev,DBLP:journals/corr/abs-2610-17205,li2026llmasjevllmsjevstyledecision}. PDP extends this formulation from sequence-level to token-level decisions by appending parallel, independent probes, each acting as a dedicated decision unit that targets a specific input token. Unlike methods that read frozen internal representations for tasks such as entity recognition \citep{popovic-farber-2024-embedded,morand-etal-2026-tommer}, PDP probes are processed through LoRA-adapted decoder layers and attend to the cached context. To target individual tokens, PDP pairs a probe embedding with the target token's position embedding, a mechanism also used by SpanDec \citep{maracani-etal-2026-decoding} to score spans over an encoder.

\paragraph{Cache-Compliant Adaptation and Early Exit.}
PDP uses Activated LoRA (aLoRA) \citep{DBLP:journals/corr/abs-2504-12397}, an extension of LoRA \citep{hu2022lora} that adapts only tokens following its invocation so that KV caches computed on the base model can be reused. Inference cost can be reduced further via early exit, which has been applied at the sentence level \citep{xin-etal-2020-deebert}, to autoregressive decoding \citep{3600270.3601539,elhoushi-etal-2024-layerskip} and to individual tokens in encoder-based tagging \citep{li-etal-2021-accelerating}. 

\paragraph{Streaming Labelling.}
Streaming sequence labelling requires predicting from partial context and correcting labels as new tokens arrive \citep{madureira-schlangen-2020-incremental}, addressed through incremental transformer inference \citep{kahardipraja-etal-2021-towards}, wait-and-revise policies \citep{chen-etal-2022-teaching,kahardipraja-etal-2023-tapir} and recomputation-limiting encoders \citep{kaushal-etal-2023-efficient}, and for decoders through probing classifiers \citep{popovic-farber-2024-embedded} and streaming span rescorers \citep{glinerstream, zaratiana-etal-2024-gliner}. 
PDP probes can be issued for any token at any point and re-evaluated selectively as additional context becomes available.

\section{Methodology}

\begin{figure*}[t]
\centering
\captionsetup{type=figure}
\includegraphics[width=0.9\textwidth]{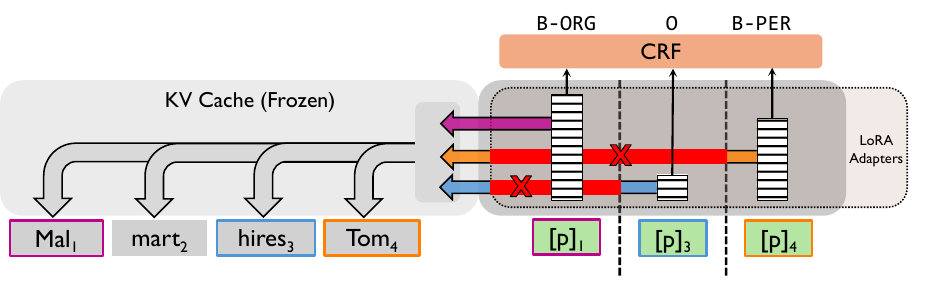}
\caption{\label{main_arch}Overview of parallel decision probes (PDP). Probes share the position ID of their target word and attend to the full input sequence (via the frozen cache), but not to other probes. Probes exit independently.}
\end{figure*}

Figure \ref{main_arch} provides an overview of the method. Given an input sequence of $m$ words, PDP appends one probe per word and assigns a BIO tag to every word in a single parallel forward pass of an $L$-layer decoder. To adapt the decoder for sequence labelling, PDP fine-tunes aLoRA adapters that activate exclusively at probe positions, jointly with a linear classification head and a linear-chain CRF. Because input tokens are processed strictly by the frozen base weights, PDP is natively compatible with KV cache reuse: it operates directly over an existing base model cache without modifying it (allowing multiple task-specific adapters to share a single cached prefix).

\subsection{Probing Architecture}

PDP appends a dedicated probe token for each word $i \in \{1, \dots, m\}$, \textit{targeting the token position $p_i$ of that word's first subword}; the remaining subwords receive no probe. Assigning each probe the same position ID $p_i$ binds it directly to its target word through the positional embedding. 

All $m$ probes are evaluated simultaneously in a single forward pass, either jointly with the input tokens or directly over their precomputed KV cache. The attention mask restricts each probe to attend to the full input sequence and to itself, but not to any other probe. This yields full bidirectional context over the input while preserving mutual independence across probes. At the final layer, each probe's hidden state passes through the decoder's final normalisation layer and the linear head to produce tag emission scores.

\subsection{Probe Representations and Hybrid Decoders}
\label{probes}
We compare two probe input representations:

    \textbf{PDP-Learned (PDP-L)} assigns all probes a single shared, learned embedding, relying exclusively on position ID $p_i$ to address the target word.
    
    \textbf{PDP-Copied (PDP-C)} initialises each probe with the frozen input embedding of its target word's first subword alongside $p_i$, combining lexical and positional cues.

This distinction is consequential for hybrid attention models that replace most self-attention layers with linear-attention layers (e.g., Gated DeltaNet; \citealp{yang2025gated}). Because linear-attention layers compress the prefix into a recurrent state and typically do not use position IDs, probes
cannot directly address the target token by $p_i$. Under PDP-L, identical probe inputs leave all probes indistinguishable until the first standard-attention layer, and positional addressing remains restricted to the few standard-attention layers (e.g., only a quarter of all layers), limiting direct access to target token representations. PDP-C resolves this limitation by seeding each probe with its target token embedding, enabling content-based retrieval directly from the recurrent state from the first layer onward.

\subsection{Training and Sequence Decoding}

Because probes do not attend to each other, sequence-level label consistency is enforced via a linear-chain CRF with a learned transition matrix and standard BIO constraints. At inference time, the optimal tag sequence is decoded with Viterbi.

To enable early exit without additional parameters, the same final normalisation layer and linear head are applied to probe states at a set of intermediate exit layers $\mathcal{E}$ (every third layer prior to $L$), producing per-layer emission scores $s^{(l)}$. We jointly fine-tune the aLoRA weights, linear head, CRF transition matrix and, for PDP-L, the shared probe embedding under the objective:
\begin{equation*}
  \mbox{\small$\displaystyle
    \mathcal{L} = \mathcal{L}_{\mathrm{CRF}}\!\left(s^{(L)}\right)
                + \mathcal{L}_{\mathrm{CE}}\!\left(s^{(L)}\right)
                + \lambda \sum_{l \in \mathcal{E}} \frac{l}{L}\,\mathcal{L}_{\mathrm{CE}}\!\left(s^{(l)}\right),
  $}
\end{equation*}
where $\mathcal{L}_{\mathrm{CE}}$ denotes per-word cross-entropy and $\lambda = 0.3$. The cross-entropy terms make per-word emissions informative in isolation, which early exit and selective labelling rely on; we verify in Section \ref{exit_loss_ablation} that adding intermediate-layer loss does not degrade full-depth performance.

\subsection{Inference Modes}

Mutual probe independence enables four inference modes without retraining or recomputing the base KV cache.

\textbf{(1) Early Exit.}
At each exit layer $l \in \mathcal{E}$, any probe whose maximum softmax probability reaches a threshold $\tau$ retains its current emission scores and exits early, independent of other probes. Viterbi then decodes the resulting mixed-depth emissions. Because probes do not interact, removing an exited probe from later layers has no effect on remaining probes, making early exit exact.

\textbf{(2) Streaming.}
With a probing lookahead of $k$ words, the probe for word $i$ attends only to the input prefix up to the end of word $\min(i+k, m)$ and to itself, allowing it to execute as soon as that word arrives ($k=0$ probes each word immediately). Decoding is decoupled from probing: emissions can be decoded greedily as they arrive, or buffered for deferred Viterbi after a delay.

\textbf{(3) Selective and (4) Corrective Labelling.}
PDP can be applied selectively to any subset of words (e.g., a retrieved passage or tool output), yielding emissions identical to a full pass. Likewise, any previously predicted label can be corrected whenever additional context becomes available by re-probing that word over the updated prefix, at the cost of a single probe forward pass.

\section{Experimental Setup}

\subsection{Benchmarks and Models}

To cover both sparse and dense labelling, we evaluate on three benchmarks of increasing mention density: ACE05 event detection \citep{doddington-etal-2004-automatic} (33 types; \textit{$0.2$ mentions per test sentence}), OntoNotes 5.0 named entity recognition \citep{weischedel2013ontonotes} (18 types; $1.6$) and MedMentions ST21pv biomedical concept recognition \citep{DBLP:journals/corr/abs-1902-09476} (21 types; $4.2$). See Appendix \ref{data} for dataset preprocessing details.
We use four instruction-tuned LLMs: Qwen3-4B-Instruct-2507 \citep{yang2025qwen3technicalreport}, Qwen3.5-4B \citep{qwen2026qwen35} (a hybrid architecture with 24 Gated DeltaNet and 8 standard-attention layers), Llama-3.1-8B-Instruct \citep{grattafiori2024llama3herdmodels} and Gemma-3-4B-it \citep{gemmateam2025gemma3technicalreport}.

\subsection{Baselines}

All baselines share the same backbones, data and LoRA configuration.

Our primary baseline is \textbf{Gen-aLoRA}, which generates a compact JSON list of labelled spans using an aLoRA adapter active only after the input sequence, directly comparing autoregressive generation against parallel probing under the same adapter mechanism.

To isolate the effect of aLoRA versus standard LoRA (Section \ref{standard_lora}), we also evaluate \textbf{Gen-LoRA} and \textbf{Full-LoRA Probing}. These are identical to Gen-aLoRA and PDP respectively, except that LoRA is also applied to the input sequence, forfeiting base model KV cache reuse.

\subsection{Training and Evaluation}

Each input sentence is formatted as a single user turn in the model's chat template without any task instruction. All methods use LoRA rank 16 on all linear layers and a learning rate of $3\times10^{-4}$, selected via a dev-set sweep; we retain the checkpoint with the highest dev F1 (Appendix \ref{training}). We report micro-F1 with exact span and label matching. Unless stated otherwise, PDP predictions are decoded with Viterbi over the entire sentence at full depth.

\section{Results, Discussion and Ablations}

Table \ref{main_f1} reports micro-F1 for PDP-L, PDP-C and Gen-aLoRA across all backbones and benchmarks. We test significance within each setting via a paired bootstrap over the test set (10{,}000 resamples) and across all 12 model-benchmark pairs via a Wilcoxon signed-rank test.

\begin{table}
\centering
\small
\begin{tabular}{lccc}
\toprule
\textbf{Model} & \textbf{PDP-L} & \textbf{PDP-C} & \textbf{Gen-aLoRA} \\
\midrule
\multicolumn{4}{l}{\textit{ACE05}} \\
Qwen3-4B (S)    & \textbf{69.6} & 68.9 & 61.6$^*$ \\
Qwen3.5-4B (H)  & 59.1$^*$ & \textbf{68.2} & 64.8$^*$ \\
Llama-3.1-8B (S) & 67.4 & \textbf{69.1} & 61.5$^*$ \\
Gemma-3-4B (S)   & 67.8 & \textbf{69.2} & 62.1$^*$ \\
\midrule
\multicolumn{4}{l}{\textit{OntoNotes}} \\
Qwen3-4B (S)    & \textbf{89.0} & 88.4 & 87.6$^*$ \\
Qwen3.5-4B (H)   & 83.4$^*$ & \textbf{87.5} & 87.1\phantom{$^*$} \\
Llama-3.1-8B (S) & 89.6 & \textbf{90.0} & 87.8$^*$ \\
Gemma-3-4B (S)   & 88.3 & \textbf{89.5}$^*$ & 85.0$^*$ \\
\midrule
\multicolumn{4}{l}{\textit{MedMentions}} \\
Qwen3-4B (S)   & \textbf{65.9} & 64.9 & 61.3$^*$ \\
Qwen3.5-4B (H)   & 62.6$^*$ & \textbf{64.6} & 61.7$^*$ \\
Llama-3.1-8B (S) & 65.3 & \textbf{65.9} & 62.2$^*$ \\
Gemma-3-4B (S)   & \textbf{64.7} & 64.1 & 58.4$^*$ \\
\bottomrule
\end{tabular}
\caption{Micro-F1 across all 12 model-benchmark pairs, with the highest score per row in bold. $^*$ indicates a significant difference (paired bootstrap, $p < 0.05$) relative to PDP-L on standard-attention models (S) and PDP-C on the hybrid model (H). 
}
\label{main_f1}
\end{table}

\paragraph{PDP vs.\ Gen-aLoRA.}
PDP outperforms Gen-aLoRA in all 12 settings, by $3.9$ F1 on average, with the largest gains on the harder ACE05 and MedMentions benchmarks. The gap stems mainly from precision, which PDP improves in all settings, by up to $10.0$ points on MedMentions at comparable recall. Generation predicts substantially more spurious spans (Appendix \ref{extended_accuracy}).

\paragraph{PDP-L vs.\ PDP-C.}
On the three standard-attention models, PDP-L and PDP-C are effectively interchangeable: only one of nine differences is significant. On the hybrid Qwen3.5-4B, however, PDP-C outperforms PDP-L by $2.0$ to $9.2$ F1, as only its 8 standard-attention layers allow positional addressing, whereas the copied embedding in PDP-C supplies token identity from the first layer (Appendix \ref{hybrid}). The choice of probe input therefore matters only for hybrid architectures.

\subsection{Comparison with Standard LoRA}
\label{standard_lora}

We compare PDP against Full-LoRA Probing and Gen-LoRA, the standard LoRA counterparts of PDP and Gen-aLoRA (Appendix \ref{extended_accuracy}). PDP achieves statistical parity with Full-LoRA Probing overall and holds a small but significant advantage over Gen-LoRA across settings ($+0.6$ F1) on average. Restricting adaptation to the probes therefore costs PDP no accuracy, whereas it lowers the F1 of generation by $3.3$ points on average, with Gen-aLoRA trailing Gen-LoRA in all settings. PDP thus combines the accuracy of full-sequence fine-tuning with reuse of the base model KV cache.

\subsection{Efficiency}
\label{efficiency}

Table \ref{efficiency_table} summarises inference and training efficiency on a single RTX 5090 (Appendix \ref{extended_efficiency}). PDP-L and PDP-C incur identical latency, as they differ only in the probe input vector. Probing only the first subword of each word reduces the number of probes by $10$-$20$\% relative to the number of tokens, lowering inference and training cost.

\begin{table}[t]
\centering
\small
\setlength{\tabcolsep}{4pt}
\begin{tabular}{lccc}
\toprule
  & \multicolumn{2}{c}{\textbf{Inference}} & \\
\cmidrule(lr){2-3}
\textbf{Benchmark} & \textbf{With cache} & \textbf{Without cache} & \textbf{Training} \\
\midrule
ACE05       & \phantom{0}8--16$\times$ & \phantom{0}3--8$\times$\phantom{0} & 1.5--1.9$\times$ \\
OntoNotes   & 23--46$\times$           & \phantom{0}8--20$\times$           & 1.9--2.1$\times$ \\
MedMentions & 37--63$\times$           & 14--28$\times$                     & 2.5--2.8$\times$ \\
\bottomrule
\end{tabular}
\caption{Speed-up of PDP (per-model ranges over the four models): inference over Gen-aLoRA with and without the input KV cache (batch size 32), and training per epoch over Gen-LoRA.}
\label{efficiency_table}
\end{table}

\paragraph{Inference.}
 PDP labels text $8$-$63\times$ faster than Gen-aLoRA in the cached setting, and $3$-$28\times$ faster without cache. The speed-up scales with mention density because generative decoding latency grows with the number of output tokens, whereas PDP executes all probes in a single parallel pass whose cost depends only on input length. 

 \paragraph{Training.}
PDP trains $1.5$--$2.8\times$ faster than Gen-LoRA, for two reasons. Because the input is not adapted, PDP trains $1.4$--$2.1\times$ faster than Full-LoRA Probing; and because it labels through decisions rather than generation, it trains up to $1.9\times$ faster than Gen-aLoRA on mention-dense datasets. Reusing the input KV cache across epochs reduces training time by a further $1.3\times$ on Qwen3-4B, and probe independence enables further speed-ups through subsampled training (Section \ref{capabilities}).

\subsection{Capabilities from Probe Independence}
\label{capabilities}

\paragraph{Early Exit.}
We evaluate adaptive early exit at various confidence thresholds ($\tau \in \{0.90, 0.95, 0.99\}$) across all settings (Appendix \ref{early_exit_details}). At $\tau = 0.99$, probes pass through $2.6$--$10.3\times$ fewer layers at a mean drop of only $1.5$ F1. Because non-mention (\texttt{O}) probes generally exit early, probes run fewer layers on average on benchmarks with lower mention density: averaged across models, ACE05 exits at $3.5$ layers, OntoNotes at $4.8$ and MedMentions at $11.6$. 
Adaptive exit also outperforms exiting all probes at a single fixed layer at the same average depth, by up to $16.8$ F1.
As a consequence of confidence thresholding, early exit concentrates compute on harder tokens. At $\tau = 0.99$, mention probes (\texttt{B}/\texttt{I}) run $2.2$-$3.5\times$ deeper than \texttt{O} probes, and misclassified probes run substantially deeper than correct ones (e.g.\ $23$-$28$ vs.\ $8$-$11$ layers on MedMentions), yielding a zero-cost uncertainty signal at the token level.

\paragraph{Streaming.}
\label{streaming}
We evaluate PDP on the three standard-attention models using causal greedy decoding across lookaheads $k \in \{0, 1, 2, 3, 5\}$, with each label delayed by $k$ words (\textit{delayed probing}; Appendix \ref{streaming_details}). Zero-delay probing ($k=0$) drops by up to $22.5$ F1 relative to full-context probing, yet a delay of just three words ($k=3$) recovers nearly all of this performance, reaching at least $96\%$ of full-context F1 across all settings. Real-time pipelines can therefore achieve near-full accuracy with minimal latency.

Under the same $k$-word latency budget, delayed probing consistently beats \textit{delayed decoding}, which probes at $k=0$ and commits via deferred Viterbi over the same window. At $k=3$, delayed probing outperforms delayed decoding by $2.4$--$10.7$ F1 on average; attending directly to right context is more informative than propagating $k=0$ emissions through CRF transitions.

\paragraph{Subsampled Training.}
Because probes are independent, any subset of them can be omitted during training: omitted probes are never computed, and remaining ones are unaffected. Subsampling therefore saves computational cost directly, unlike loss masking, which still processes every token. We apply it to non-mention (\texttt{O}) probes, 
both to reduce cost and rebalance labels: at each epoch, we retain all non-\texttt{O} probes, their immediate \texttt{O} neighbours (preserving mention boundaries and valid CRF transitions) and a random fraction $p$ of the remaining \texttt{O} probes (Appendix \ref{subsampling_details}). On ACE05 with Qwen3-4B, setting $p = 0.1$ ($15\%$ of probes retained) speeds up training by $1.8\times$ with no accuracy loss. More aggressive subsampling ($p = 0.03$, $2.7\times$ faster) lowers accuracy due to class-prior shift, which a dev-tuned additive bias on the \texttt{O} emission largely recovers. Because the fraction of retained probes scales with label sparsity, the savings are largest on sparse data.

\subsection{Ablations}
\label{ablations}

We ablate four design choices beyond the aLoRA vs. LoRA comparison in Section \ref{standard_lora} (Appendix \ref{ablations_details}).

\paragraph{Probe Independence.}
Allowing probe $i$ to attend to earlier probes $j < i$ (analogous to the second copy in \citet{kukic-etal-2026-sequence, ewais-etal-2026-just}) changes F1 by at most $0.9$ points on Qwen3-4B across all three benchmarks, with no statistically significant difference in any setting. Enforcing independence therefore incurs no accuracy penalty.

\paragraph{Intermediate Exit Losses.}
\label{exit_loss_ablation}
Removing intermediate layer cross-entropy loss across all 12 settings has no significant overall effect at full depth (mean $-0.29$ F1). Without this loss, however, early-exit performance collapses.

\paragraph{CRF Decoding.}
In selective labelling, the neighbours of a labelled word may not be probed, and its label is then decoded without CRF context. To quantify the potential cost, we replace Viterbi with per-probe argmax, which lowers F1 by $4.8$ on average across all 12 settings, with larger accuracy drops at higher mention densities.

\paragraph{Right Context.}
The streaming experiments (Section \ref{streaming}) withhold right context from PDP only at inference. We additionally \textit{train} probes without right context (Causal PDP) on the nine standard-attention settings. Causal PDP scores $5.8$ F1 below PDP on average, with the largest drop for mentions near the start of a sentence ($10.9$ F1 in the first fifth versus $3.3$ in the last), where most of the sentence lies to the right of the mention. For streaming, Causal PDP is competitive at zero delay; from a delay of one word onwards, delayed probing with PDP outperforms it in all settings.

\section{Conclusion}

We introduce PDP, which labels text through mutually independent probes over a decoder's KV cache, matching or exceeding fine-tuned baselines in accuracy at a fraction of their inference and training cost. 
Probe independence also enables early exit, subsampled training, streaming, and selective and corrective labelling.
 
\section*{Limitations}
Our study spans open-weight models of up to 8B parameters and sentence-level benchmarks covering a wide range of mention densities; extending it to larger models, other linear-attention architectures (such as Mamba-2) and document-level benchmarks remains future work. 

For this study, we focus on flat sequence labelling; PDP can be extended to nested or overlapping mentions without changing the probing mechanism, but this setting is left for future work. Finally, streaming and other inference modes were evaluated in a simulated setting and remain to be tested in production systems and agentic workflows.

\bibliography{custom}

\appendix

\section{Appendix}
\label{appendix}

\subsection{Datasets}
\label{data}

ACE05 (\url{https://catalog.ldc.upenn.edu/LDC2006T06}) uses the standard TextEE split (\url{https://github.com/ej0cl6/TextEE}). For OntoNotes 5.0 (CoNLL-2012 release, english\_v4; \url{https://huggingface.co/datasets/ontonotes/conll2012_ontonotesv5}) and MedMentions (ST21pv, with its official document splits; \url{https://github.com/chanzuckerberg/MedMentions}), whole documents are sampled with a fixed seed until each split reaches at least 16,500 training, 2,000 development and 1,000 test sentences, giving training sets of the size of ACE05; no document is shared across splits. Scores on these two benchmarks are therefore not comparable with published results. ACE05 scores are only comparable with results that use the TextEE split. Table \ref{data_stats} reports benchmark statistics.

For labelling, we define words as maximal alphanumeric sequences or single punctuation characters. A word whose first token is shared with the preceding word receives no probe and adopts the preceding word's label.

\begin{table}[h]
\centering
\small
\setlength{\tabcolsep}{3.5pt}
\begin{adjustbox}{max width=\columnwidth}
\begin{tabular}{lcccccc}
\toprule
 & & & & & Test & Per \\
Benchmark & Types & Train & Dev & Test & mentions & sent. \\
\midrule
ACE05 & 33 & 16,531 & 1,870 & 2,519 & 563 & 0.22 \\
OntoNotes & 18 & 16,624 & 2,074 & 1,006 & 1,573 & 1.56 \\
MedMentions & 21 & 16,507 & 2,008 & 1,008 & 4,191 & 4.16 \\
\bottomrule
\end{tabular}
\end{adjustbox}
\caption{Benchmark statistics (sentences).}
\label{data_stats}
\end{table}

\subsection{Training Details}
\label{training}

All methods are trained with identical hyperparameters (Table \ref{hparams}).
Each configuration is trained once. The LoRA learning rate was selected by a sweep on Qwen3-4B (Table \ref{lr}) and used for all models.

\begin{table}[!t]
\centering
\small 
\renewcommand{\arraystretch}{1.15}
\begin{tabularx}{\columnwidth}{>{\raggedright\arraybackslash}p{0.38\columnwidth} >{\raggedright\arraybackslash}X}
\toprule
\textbf{Setting} & \textbf{Value} \\
\midrule
LoRA rank / $\alpha$ / dropout & 16 / 32 / 0.05 \\
\midrule
LoRA targets & all linear layers (incl.\ Gated DeltaNet projections) \\
\midrule
Learning rate (LoRA) & $3\times10^{-4}$ \\
\midrule
Learning rate (head, CRF, probe embedding) & $10^{-3}$ \\
\midrule
Optimiser / schedule & AdamW, cosine, 3\% warm-up \\
\midrule
Epochs / batch size & 5 / 16 \\
\midrule
Exit layers / $\lambda$ & every third layer / 0.3 \\
\midrule
Checkpoint selection & best development F1 \\
\midrule
Precision / hardware & bf16 / one RTX 5090 \\
\bottomrule
\end{tabularx}
\caption{Training hyperparameters, shared by all methods.}
\label{hparams}
\end{table}

\begin{table}[!htbp]
\centering
\small
\begin{adjustbox}{max width=\columnwidth}
\begin{tabular}{llccc}
\toprule
Benchmark & Method & $3{\times}10^{-5}$ & $3{\times}10^{-4}$ & $3{\times}10^{-3}$ \\
\midrule
ACE05 & PDP-L & 73.4 & \textbf{73.9} & 17.5 \\
 & Full-LoRA & 74.1 & \textbf{74.4} & 0.0 \\
 & Gen-aLoRA & 63.4 & \textbf{65.7} & 8.1 \\
 & Gen-LoRA & 69.6 & \textbf{72.9} & 8.9 \\
\midrule
OntoNotes & PDP-L & 91.7 & \textbf{93.1} & --- \\
 & Full-LoRA & \textbf{92.8} & 92.5 & --- \\
 & Gen-aLoRA & 83.3 & \textbf{89.4} & --- \\
 & Gen-LoRA & 88.9 & \textbf{92.4} & --- \\
\midrule
MedMentions & PDP-L & 63.7 & \textbf{63.9} & 52.6 \\
 & Full-LoRA & \textbf{65.7} & 64.6 & --- \\
 & Gen-aLoRA & 58.6 & \textbf{61.1} & --- \\
 & Gen-LoRA & 61.7 & \textbf{63.9} & --- \\
\bottomrule
\end{tabular}
\end{adjustbox}
\caption{LoRA learning-rate sweep on Qwen3-4B (dev F1; OntoNotes and MedMentions on a 500-sentence dev subset). `---': training stopped after dev F1 collapsed.}
\label{lr}
\end{table}

\subsection{Extended Accuracy and Statistical Tests}
\label{extended_accuracy}

Within each setting, we compare methods with a paired bootstrap over test sentences (10,000 resamples, percentile 95\% confidence intervals, two-sided $p$); all per-setting confidence intervals in this appendix are computed this way. Table \ref{agg} compares PDP with each alternative across the 12 settings. For statistical tests, we use PDP-L for the standard-attention models and PDP-C for Qwen3.5-4B. Tables \ref{all} and \ref{pr} give per-setting F1, precision and recall for all methods, and Table \ref{fp} breaks down false positives.

\begin{table*}[!t]
\centering
\small
\begin{adjustbox}{max width=\textwidth}
\begin{tabular}{lccccc}
\toprule
PDP vs. & Settings & Wins / losses & Mean $\Delta$ F1 [95\% CI] & Wilcoxon $p$ & Sig.\ better / worse \\
\midrule
Gen-aLoRA & 12 & 12 / 0 & $+3.92$ [$+2.49$, $+5.34$] & 0.0005 & 11 / 0 \\
Gen-LoRA & 12 & 9 / 3 & $+0.63$ [$+0.11$, $+1.14$] & 0.0269 & 0 / 0 \\
Full-LoRA Probing & 12 & 5 / 7 & $-0.24$ [$-0.82$, $+0.34$] & 0.3804 & 0 / 1 \\
Causal PDP & 9 & 9 / 0 & $+5.75$ [$+4.08$, $+7.42$] & 0.0039 & 8 / 0 \\
\bottomrule
\end{tabular}
\end{adjustbox}
\caption{Comparison of PDP with each alternative across settings. The last column counts settings with a significant difference (paired bootstrap).}
\label{agg}
\end{table*}

\begin{table*}[!t]
\centering
\small
\begin{adjustbox}{max width=\textwidth}
\begin{tabular}{llcccccc}
\toprule
Benchmark & Model & PDP-L & PDP-C & Causal PDP & Full-LoRA & Gen-aLoRA & Gen-LoRA \\
\midrule
ACE05 & Qwen3-4B & \underline{69.6} & 68.9 & 65.2$^*$ & 68.2 & 61.6$^*$ & 67.2 \\
 & Qwen3.5-4B & 59.1$^*$ & \underline{68.2} & -- & 67.4 & 64.8$^*$ & 67.5 \\
 & Llama-3.1-8B & \underline{67.4} & 69.1 & 65.6 & 66.5 & 61.5$^*$ & 65.9 \\
 & Gemma-3-4B & \underline{67.8} & 69.2 & 64.2$^*$ & 69.1 & 62.1$^*$ & 67.9 \\
\midrule
OntoNotes & Qwen3-4B & \underline{89.0} & 88.4 & 81.2$^*$ & 90.1 & 87.6$^*$ & 88.4 \\
 & Qwen3.5-4B & 83.4$^*$ & \underline{87.5} & -- & 89.1$^*$ & 87.1 & 87.9 \\
 & Llama-3.1-8B & \underline{89.6} & 90.0 & 81.2$^*$ & 90.0 & 87.8$^*$ & 89.8 \\
 & Gemma-3-4B & \underline{88.3} & 89.5$^*$ & 81.1$^*$ & 89.2 & 85.0$^*$ & 87.5 \\
\midrule
MedMentions & Qwen3-4B & \underline{65.9} & 64.9 & 59.0$^*$ & 65.9 & 61.3$^*$ & 65.0 \\
 & Qwen3.5-4B & 62.6$^*$ & \underline{64.6} & -- & 65.2 & 61.7$^*$ & 64.4 \\
 & Llama-3.1-8B & \underline{65.3} & 65.9 & 58.6$^*$ & 65.5 & 62.2$^*$ & 65.3 \\
 & Gemma-3-4B & \underline{64.7} & 64.1 & 59.7$^*$ & 64.6 & 58.4$^*$ & 63.6 \\
\bottomrule
\end{tabular}
\end{adjustbox}
\caption{Test F1 for all methods. Underlined: PDP (PDP-L on standard-attention models, PDP-C on the hybrid Qwen3.5-4B). $^*$: significantly different from PDP (paired bootstrap, $p<0.05$). Causal PDP is not defined for the linear-attention layers of the hybrid model.}
\label{all}
\end{table*}

\begin{table*}[!t]
\centering
\footnotesize
\setlength{\tabcolsep}{4pt}
\begin{adjustbox}{max width=\textwidth}
\begin{tabular}{llcccccc}
\toprule
Benchmark & Model & PDP-L & PDP-C & Causal PDP & Full-LoRA & Gen-aLoRA & Gen-LoRA \\
\midrule
ACE05 & Qwen3-4B & 71.4 / 67.9 & 72.2 / 65.9 & 67.3 / 63.2 & 72.5 / 64.5 & 63.0 / 60.2 & 69.0 / 65.4 \\
 & Qwen3.5-4B & 64.9 / 54.2 & 72.0 / 64.8 & -- & 70.8 / 64.3 & 67.0 / 62.7 & 67.5 / 67.5 \\
 & Llama-3.1-8B & 68.8 / 66.1 & 73.8 / 65.0 & 70.8 / 61.1 & 70.4 / 63.1 & 63.7 / 59.3 & 68.5 / 63.6 \\
 & Gemma-3-4B & 71.5 / 64.5 & 71.7 / 67.0 & 68.2 / 60.6 & 73.9 / 64.8 & 63.0 / 61.3 & 67.2 / 68.6 \\
\midrule
OntoNotes & Qwen3-4B & 88.2 / 89.8 & 87.6 / 89.3 & 80.8 / 81.6 & 89.5 / 90.7 & 86.8 / 88.3 & 87.2 / 89.5 \\
 & Qwen3.5-4B & 82.9 / 84.0 & 86.8 / 88.2 & -- & 87.7 / 90.5 & 85.9 / 88.4 & 86.9 / 89.1 \\
 & Llama-3.1-8B & 88.7 / 90.5 & 89.3 / 90.7 & 81.6 / 80.9 & 89.4 / 90.7 & 87.0 / 88.6 & 88.6 / 91.0 \\
 & Gemma-3-4B & 88.0 / 88.7 & 89.3 / 89.8 & 81.5 / 80.8 & 88.8 / 89.6 & 84.5 / 85.4 & 86.9 / 88.2 \\
\midrule
MedMentions & Qwen3-4B & 66.9 / 65.0 & 66.0 / 63.9 & 61.1 / 57.1 & 67.4 / 64.4 & 59.4 / 63.4 & 62.7 / 67.5 \\
 & Qwen3.5-4B & 63.8 / 61.4 & 65.4 / 63.8 & -- & 65.8 / 64.6 & 60.3 / 63.2 & 62.4 / 66.6 \\
 & Llama-3.1-8B & 66.8 / 63.9 & 68.2 / 63.8 & 59.1 / 58.2 & 66.6 / 64.4 & 59.6 / 65.0 & 63.2 / 67.4 \\
 & Gemma-3-4B & 66.3 / 63.1 & 65.2 / 62.9 & 62.0 / 57.5 & 65.3 / 63.9 & 56.3 / 60.6 & 60.9 / 66.5 \\
\bottomrule
\end{tabular}
\end{adjustbox}
\caption{Test precision / recall for all methods.}
\label{pr}
\end{table*}

\begin{table*}[!t]
\centering
\small
\begin{adjustbox}{max width=\textwidth}
\begin{tabular}{lcccccc}
\toprule
& \multicolumn{3}{c}{PDP} & \multicolumn{3}{c}{Gen-aLoRA} \\
\cmidrule(lr){2-4}\cmidrule(lr){5-7}
Benchmark & Spurious & Misbounded & Mistyped & Spurious & Misbounded & Mistyped \\
\midrule
ACE05 & 489 & 46 & 74 & 655 & 38 & 73 \\
OntoNotes & 248 & 369 & 155 & 350 & 379 & 166 \\
MedMentions & 2,076 & 2,389 & 970 & 3,751 & 2,569 & 1,057 \\
\bottomrule
\end{tabular}
\end{adjustbox}
\caption{False positives on the test sets, summed over the four models, for PDP (left) and Gen-aLoRA (right). Spurious: no overlap with any gold mention; misbounded: overlaps a gold mention with different boundaries; mistyped: correct boundaries, wrong type. Gen-aLoRA predicts more spurious spans in all 12 settings.}
\label{fp}
\end{table*}

\subsection{PDP-L vs PDP-C for Qwen3.5-4B}
\label{hybrid}

Table \ref{hybrid_exits} reports test F1 when all probes of Qwen3.5-4B are read out at a fixed exit layer. With PDP-L, all probes are identical before the first standard-attention layer (layer 4), so the layer-3 exit scores at most 2.7 F1; with PDP-C, probes are distinguishable and useful from the first layer itself.

\begin{table*}[!t]
\centering
\footnotesize
\setlength{\tabcolsep}{4pt}
\begin{adjustbox}{max width=\textwidth}
\begin{tabular}{llccccccccccc}
\toprule
Benchmark & Input & 3 & 6 & 9 & 12 & 15 & 18 & 21 & 24 & 27 & 30 & 32 \\
\midrule
ACE05 & PDP-L & 0.0 & 42.3 & 51.7 & 54.2 & 53.0 & 54.3 & 53.4 & 55.8 & 55.2 & 57.2 & 59.1 \\
 & PDP-C & 55.3 & 59.7 & 64.1 & 65.4 & 67.4 & 65.6 & 66.5 & 68.2 & 68.6 & 68.0 & 68.2 \\
OntoNotes & PDP-L & 2.7 & 50.9 & 66.1 & 68.7 & 69.0 & 69.7 & 75.5 & 77.1 & 77.4 & 78.0 & 83.4 \\
 & PDP-C & 56.7 & 73.7 & 81.1 & 82.2 & 82.0 & 83.5 & 85.6 & 85.4 & 86.2 & 85.8 & 87.5 \\
MedMentions & PDP-L & 1.5 & 29.8 & 43.7 & 47.3 & 46.8 & 49.2 & 54.3 & 57.7 & 59.3 & 60.5 & 62.6 \\
 & PDP-C & 33.5 & 50.4 & 57.0 & 58.0 & 57.7 & 58.4 & 59.4 & 60.7 & 62.0 & 62.0 & 64.6 \\
\bottomrule
\end{tabular}
\end{adjustbox}
\caption{Test F1 of Qwen3.5-4B by exit layer (all probes read out at the same layer).}
\label{hybrid_exits}
\end{table*}

\subsection{Extended Efficiency Results}
\label{extended_efficiency}

Table \ref{eff} reports inference latencies and training times. Inference latency is the total time over the test set divided by the number of samples in set, averaged over three timed passes. \emph{With cache}: the KV cache of the input exists and only the labelling cost is measured; this only applies to the methods that do not adapt the input. \emph{Without cache}: the input is encoded as well. Training time is the mean time per epoch over five epochs, excluding dev evaluation (uncached setting). 

Reusing the frozen KV cache across epochs reduces training time on Qwen3-4B by $1.26$-$1.38\times$ across PDP-L, PDP-C and Gen-aLoRA on all three benchmarks.

\begin{table*}[!t]
\centering
\scriptsize
\setlength{\tabcolsep}{3pt}
\begin{adjustbox}{max width=\textwidth}
\begin{tabular}{llccc|ccccc|cccc}
\toprule
& & \multicolumn{3}{c|}{With cache (ms)} & \multicolumn{5}{c|}{Without cache (ms)} & \multicolumn{4}{c}{Training (s/epoch)} \\
 &  & PDP-L & PDP-C & Gen-aLoRA & PDP-L & PDP-C & Full-LoRA & Gen-aLoRA & Gen-LoRA & PDP & Full-LoRA & Gen-aLoRA & Gen-LoRA \\
\midrule
ACE05 & Qwen3-4B & 1.40 & 1.38 & 17.71 & 3.01 & 3.00 & 3.19 & 19.36 & 19.87 & 149 & 218 & 154 & 223 \\
 & Qwen3.5-4B & 1.45 & 1.42 & 23.12 & 3.34 & 3.31 & 3.52 & 25.09 & 26.99 & 162 & 254 & 185 & 271 \\
 & Llama-3.1-8B & 1.84 & 1.84 & 14.91 & 6.20 & 6.20 & 7.25 & 19.26 & 20.80 & 204 & 422 & 200 & 395 \\
 & Gemma-3-4B & 1.29 & 1.29 & 18.17 & 2.80 & 2.82 & 2.98 & 19.70 & 20.91 & 154 & 257 & 155 & 229 \\
\midrule
OntoNotes & Qwen3-4B & 1.66 & 1.67 & 58.84 & 3.62 & 3.65 & 3.98 & 61.02 & 61.32 & 163 & 235 & 216 & 307 \\
 & Qwen3.5-4B & 1.75 & 1.74 & 79.74 & 4.02 & 4.02 & 4.39 & 81.46 & 81.79 & 175 & 266 & 248 & 357 \\
 & Llama-3.1-8B & 2.51 & 2.51 & 56.94 & 7.55 & 7.56 & 8.87 & 61.84 & 64.30 & 228 & 454 & 281 & 489 \\
 & Gemma-3-4B & 1.51 & 1.51 & 64.03 & 3.31 & 3.32 & 3.59 & 65.85 & 65.48 & 164 & 237 & 214 & 307 \\
\midrule
MedMentions & Qwen3-4B & 2.43 & 2.44 & 141.04 & 5.18 & 5.21 & 5.82 & 143.68 & 129.38 & 211 & 309 & 390 & 529 \\
 & Qwen3.5-4B & 2.43 & 2.43 & 151.93 & 5.46 & 5.46 & 6.16 & 155.01 & 158.84 & 226 & 351 & 432 & 602 \\
 & Llama-3.1-8B & 3.61 & 3.61 & 134.61 & 9.82 & 9.83 & 11.54 & 140.64 & 152.80 & 297 & 575 & 521 & 837 \\
 & Gemma-3-4B & 2.06 & 2.06 & 122.78 & 4.40 & 4.39 & 4.93 & 124.60 & 128.00 & 210 & 294 & 375 & 516 \\
\bottomrule
\end{tabular}
\end{adjustbox}
\caption{Per-model latency (ms per sentence, at batch size 32) with and without the input KV cache, and training time (s per epoch).}
\label{eff}
\end{table*}

\subsection{Early Exit}
\label{early_exit_details}

A probe exits at the first exit layer at which its maximum label probability reaches $\tau$; exited probes are removed from all later layers. Depth is the average number of layers a probe runs. Table \ref{ee} gives results per setting, Table \ref{fixed} compares adaptive exit with exiting all probes at a fixed layer of the same average depth, and Table \ref{depth} breaks down exit depth by label and correctness. 

\begin{table*}[!t]
\centering
\small
\begin{adjustbox}{max width=\textwidth}
\begin{tabular}{llcc|ccc}
\toprule
Benchmark & Model & Layers & Full & $\tau{=}0.90$ & $\tau{=}0.95$ & $\tau{=}0.99$ \\
\midrule
ACE05 & Qwen3-4B & 36 & 69.6 & 61.9 / 3.1 & 64.1 / 3.2 & 67.2 / 3.5 \\
 & Qwen3.5-4B & 32 & 68.2 & 63.2 / 3.1 & 65.0 / 3.2 & 67.4 / 3.6 \\
 & Llama-3.1-8B & 32 & 67.4 & 61.0 / 3.1 & 61.0 / 3.2 & 64.9 / 3.4 \\
 & Gemma-3-4B & 34 & 67.8 & 58.7 / 3.1 & 61.4 / 3.2 & 64.4 / 3.5 \\
\midrule
OntoNotes & Qwen3-4B & 36 & 89.0 & 81.7 / 3.7 & 84.4 / 4.0 & 87.5 / 4.8 \\
 & Qwen3.5-4B & 32 & 87.5 & 79.1 / 4.0 & 81.3 / 4.5 & 86.2 / 5.6 \\
 & Llama-3.1-8B & 32 & 89.6 & 83.1 / 3.4 & 85.6 / 3.6 & 87.3 / 4.1 \\
 & Gemma-3-4B & 34 & 88.3 & 81.2 / 3.6 & 83.9 / 3.9 & 87.0 / 4.8 \\
\midrule
MedMentions & Qwen3-4B & 36 & 65.9 & 58.8 / 6.3 & 61.4 / 7.7 & 64.4 / 11.3 \\
 & Qwen3.5-4B & 32 & 64.6 & 59.0 / 6.9 & 61.4 / 8.4 & 64.2 / 12.3 \\
 & Llama-3.1-8B & 32 & 65.3 & 60.2 / 5.6 & 62.4 / 6.9 & 64.9 / 10.0 \\
 & Gemma-3-4B & 34 & 64.7 & 59.7 / 7.1 & 62.6 / 8.9 & 64.8 / 12.8 \\
\bottomrule
\end{tabular}
\end{adjustbox}
\caption{Early exit: test F1 at full depth and F1 / average depth at each threshold.}
\label{ee}
\end{table*}

\begin{table}[H]
\centering
\small
\begin{adjustbox}{max width=\columnwidth}
\begin{tabular}{llccc}
\toprule
Benchmark & Model & Adaptive (depth) & Fixed (layer) & $\Delta$ \\
\midrule
ACE05 & Qwen3-4B & 67.2 (3.5) & 52.1 (3) & $+15.1$ \\
 & Qwen3.5-4B & 67.4 (3.6) & 55.3 (3) & $+12.1$ \\
 & Llama-3.1-8B & 64.9 (3.4) & 52.8 (3) & $+12.1$ \\
 & Gemma-3-4B & 64.4 (3.5) & 47.6 (3) & $+16.8$ \\
\midrule
OntoNotes & Qwen3-4B & 87.5 (4.8) & 74.9 (6) & $+12.6$ \\
 & Qwen3.5-4B & 86.2 (5.6) & 73.7 (6) & $+12.5$ \\
 & Llama-3.1-8B & 87.3 (4.1) & 71.2 (3) & $+16.1$ \\
 & Gemma-3-4B & 87.0 (4.8) & 79.4 (6) & $+7.6$ \\
\midrule
MedMentions & Qwen3-4B & 64.4 (11.3) & 56.3 (12) & $+8.1$ \\
 & Qwen3.5-4B & 64.2 (12.3) & 58.0 (12) & $+6.2$ \\
 & Llama-3.1-8B & 64.9 (10.0) & 58.3 (9) & $+6.6$ \\
 & Gemma-3-4B & 64.8 (12.8) & 59.3 (12) & $+5.5$ \\
\bottomrule
\end{tabular}
\end{adjustbox}
\caption{Adaptive early exit at $\tau=0.99$ versus fixed uniform exit layer at similar average depth (test F1).}
\label{fixed}
\end{table}

\begin{table*}[!t]
\centering
\footnotesize
\begin{adjustbox}{max width=\textwidth}
\begin{tabular}{lcccccc}
\toprule
Setting & Layers & O & B & I & Correct & Wrong \\
\midrule
Qwen3-4B / ACE05 & 36 & 3.4 & 10.5 & 10.4 & 3.4 & 11.5 \\
Qwen3.5-4B / ACE05 & 32 & 3.5 & 12.2 & 10.2 & 3.5 & 12.6 \\
Llama-3.1-8B / ACE05 & 32 & 3.3 & 9.1 & 7.1 & 3.3 & 10.4 \\
Gemma-3-4B / ACE05 & 34 & 3.4 & 10.7 & 8.2 & 3.4 & 11.4 \\
Qwen3-4B / OntoNotes & 36 & 3.7 & 11.6 & 11.3 & 4.5 & 17.2 \\
Qwen3.5-4B / OntoNotes & 32 & 4.4 & 12.8 & 12.9 & 5.3 & 18.5 \\
Llama-3.1-8B / OntoNotes & 32 & 3.4 & 8.0 & 8.4 & 3.9 & 12.4 \\
Gemma-3-4B / OntoNotes & 34 & 3.7 & 11.8 & 11.1 & 4.5 & 17.8 \\
Qwen3-4B / MedMentions & 36 & 7.8 & 22.2 & 20.8 & 9.4 & 26.2 \\
Qwen3.5-4B / MedMentions & 32 & 9.0 & 22.3 & 22.1 & 10.6 & 25.4 \\
Llama-3.1-8B / MedMentions & 32 & 7.0 & 19.0 & 18.3 & 8.3 & 22.9 \\
Gemma-3-4B / MedMentions & 34 & 8.6 & 24.9 & 24.7 & 10.8 & 27.9 \\
\bottomrule
\end{tabular}
\end{adjustbox}
\caption{Average exit depth at $\tau=0.99$ by gold label (\texttt{O}, \texttt{B}, \texttt{I}) and by prediction correctness.}
\label{depth}
\end{table*}

\subsection{Streaming}
\label{streaming_details}

Streaming is evaluated on the three standard-attention models. With lookahead $k$, the probe for word $i$ observes the cache up to the end of word $i+k$. Under \textit{delayed probing}, each tag is committed greedily under the CRF transitions over BIO-valid tags. Under \textit{delayed decoding}, probes run at $k=0$, and the tag of word $i$ is committed after $k$ further words by deferred Viterbi over the window. Full-context F1 refers to the standard setting with the full input sequence and Viterbi decoding.

Table \ref{stream} reports delayed probing results, Table \ref{lag} compares delayed probing with delayed decoding under the same latency, and Table \ref{causal_stream} compares Causal PDP with delayed probing.

\begin{table}[H]
\centering
\small
\begin{adjustbox}{max width=\columnwidth}
\begin{tabular}{llcccccc}
\toprule
Benchmark & Model & $k{=}0$ & 1 & 2 & 3 & 5 & Full context \\
\midrule
ACE05 & Qwen3-4B & 65.7 & 69.0 & 68.1 & 68.9 & 68.8 & 69.6 \\
 & Llama-3.1-8B & 64.7 & 66.7 & 66.8 & 67.3 & 67.0 & 67.4 \\
 & Gemma-3-4B & 64.2 & 66.8 & 67.0 & 66.8 & 66.8 & 67.8 \\
\midrule
OntoNotes & Qwen3-4B & 69.5 & 79.9 & 85.0 & 86.6 & 86.9 & 89.0 \\
 & Llama-3.1-8B & 67.0 & 79.4 & 84.1 & 86.3 & 86.9 & 89.6 \\
 & Gemma-3-4B & 67.9 & 78.8 & 84.0 & 86.1 & 86.7 & 88.3 \\
\midrule
MedMentions & Qwen3-4B & 57.6 & 63.2 & 64.1 & 64.2 & 64.7 & 65.9 \\
 & Llama-3.1-8B & 55.0 & 61.9 & 63.4 & 63.8 & 64.3 & 65.3 \\
 & Gemma-3-4B & 55.4 & 60.2 & 61.9 & 62.2 & 62.4 & 64.7 \\
\bottomrule
\end{tabular}
\end{adjustbox}
\caption{Delayed probing with PDP-L.}
\label{stream}
\end{table}

\begin{table}[H]
\centering
\small
\begin{adjustbox}{max width=\columnwidth}
\begin{tabular}{lccccc}
\toprule
Benchmark & $k{=}0$ & $k{=}1$ & $k{=}2$ & $k{=}3$ & Full \\
\midrule
ACE05 & 64.8 / 64.8 & 67.5 / 65.3 & 67.3 / 65.3 & 67.7 / 65.3 & 68.3 \\
OntoNotes & 68.1 / 68.1 & 79.4 / 73.4 & 84.4 / 75.0 & 86.4 / 75.7 & 89.0 \\
MedMentions & 56.0 / 56.0 & 61.8 / 59.2 & 63.1 / 60.3 & 63.4 / 60.5 & 65.3 \\
\bottomrule
\end{tabular}
\end{adjustbox}
\caption{Delayed probing / delayed decoding with PDP-L under the same $k$-word latency (test F1, mean over the three standard-attention models).}
\label{lag}
\end{table}

\begin{table}[H]
\centering
\small
\begin{adjustbox}{max width=\columnwidth}
\begin{tabular}{llccccc}
\toprule
Benchmark & Model & Causal PDP & $k{=}0$ & 1 & 2 & 3 \\
\midrule
ACE05 & Qwen3-4B & 66.0 & 65.7 & 69.0 & 68.1 & 68.9 \\
 & Llama-3.1-8B & 66.0 & 64.7 & 66.7 & 66.8 & 67.3 \\
 & Gemma-3-4B & 64.2 & 64.2 & 66.8 & 67.0 & 66.8 \\
\midrule
OntoNotes & Qwen3-4B & 68.9 & 69.5 & 79.9 & 85.0 & 86.6 \\
 & Llama-3.1-8B & 70.2 & 67.0 & 79.4 & 84.1 & 86.3 \\
 & Gemma-3-4B & 69.8 & 67.9 & 78.8 & 84.0 & 86.1 \\
\midrule
MedMentions & Qwen3-4B & 55.9 & 57.6 & 63.2 & 64.1 & 64.2 \\
 & Llama-3.1-8B & 55.9 & 55.0 & 61.9 & 63.4 & 63.8 \\
 & Gemma-3-4B & 55.5 & 55.4 & 60.2 & 61.9 & 62.2 \\
\bottomrule
\end{tabular}
\end{adjustbox}
\caption{Causal PDP (trained without right context) at zero delay against delayed probing with PDP-L, both with strictly causal greedy decoding (test F1).}
\label{causal_stream}
\end{table}

\subsection{Subsampled Training}
\label{subsampling_details}

Table \ref{sub} presents the results for subsampled training of Qwen3-4B on ACE05. At each epoch, we keep every non-\texttt{O} probe and adjacent \texttt{O} probes, as well as remaining \texttt{O} probes with probability $p$; the CRF is applied to the retained probes in order. The \texttt{O}-bias is a single additive bias on the \texttt{O} emission, tuned on the development set after training.

At $p=0.1$, subsampling retains $15\%$, $32\%$ and $57\%$ of training probes on ACE05, OntoNotes and MedMentions, whose non-\texttt{O} probes make up $1.9\%$, $12.4\%$ and $27.3\%$ of all probes, respectively.

\begin{table}[!t]
\centering
\small
\begin{adjustbox}{max width=\columnwidth}
\begin{tabular}{llccc}
\toprule
Input & Benchmark & Independent & Dependent & $\Delta$ [95\% CI] \\
\midrule
PDP-L & ACE05 & 69.6 & 68.7 & $-0.9$ [$-3.0$, $+1.3$] \\
 & OntoNotes & 89.0 & 89.4 & $+0.4$ [$-0.6$, $+1.3$] \\
 & MedMentions & 65.9 & 65.9 & $+0.0$ [$-1.1$, $+1.1$] \\
\midrule
PDP-C & ACE05 & 68.9 & 68.7 & $-0.2$ [$-2.2$, $+1.7$] \\
 & OntoNotes & 88.4 & 89.0 & $+0.6$ [$-0.5$, $+1.7$] \\
 & MedMentions & 64.9 & 65.1 & $+0.2$ [$-0.9$, $+1.3$] \\
\bottomrule
\end{tabular}
\end{adjustbox}
\caption{Probe independence on Qwen3-4B: test F1 when probe $i$ may also attend to probes $j<i$.}
\label{dep}
\end{table}

\begin{table*}[!t]
\centering
\footnotesize
\begin{adjustbox}{max width=\textwidth}
\begin{tabular}{lcccccc}
\toprule
Variant & Probes & Steps & F1 & +\texttt{O}-bias & s/epoch & Speed-up \\
\midrule
Full training & 232,827 & 1034 & 69.6 & 68.8 & 149 & 1.0$\times$ \\
$p=0.3$ & 78,833 & 850 & 70.2 & 70.2 & 113 & 1.3$\times$ \\
$p=0.1$ & 34,832 & 647 & 69.9 & 70.2 & 84 & 1.8$\times$ \\
$p=0.03$ & 19,476 & 419 & 64.3 & 68.5 & 55 & 2.7$\times$  \\
\bottomrule
\end{tabular}
\end{adjustbox}
\caption{Subsampled training on Qwen3-4B ACE05 (PDP-L). Sentences without probes are dropped before batching, so the number of training steps falls as $p$ decreases.}
\label{sub}
\end{table*}

\subsection{Ablations}
\label{ablations_details}

Table \ref{dep} compares independent probes with probes that also attend to earlier probes, on Qwen3-4B. Table \ref{noexit} reports the effect of ablating the intermediate exit losses on full-depth F1 and on early exit. Table \ref{crf} compares Viterbi decoding with per-probe argmax. Table \ref{right} compares PDP-L with Causal PDP per setting, and Table \ref{position} presents the PDP-L F1 gain over Causal PDP by mention position in the sequence.

\begin{table*}[!t]
\centering
\footnotesize
\begin{adjustbox}{max width=\textwidth}
\begin{tabular}{lcccc}
\toprule
Setting & Viterbi F1 (P / R) & Argmax F1 (P / R) & $\Delta$ & Invalid / 1k \\
\midrule
Qwen3-4B / ACE05 & 69.6 (71.4 / 67.9) & 68.9 (71.3 / 66.6) & $-0.7$ & 0.33 \\
Qwen3.5-4B / ACE05 & 68.2 (72.0 / 64.8) & 67.5 (70.7 / 64.7) & $-0.7$ & 0.39 \\
Llama-3.1-8B / ACE05 & 67.4 (68.8 / 66.1) & 66.1 (67.5 / 64.7) & $-1.3$ & 0.48 \\
Gemma-3-4B / ACE05 & 67.8 (71.5 / 64.5) & 66.8 (70.6 / 63.4) & $-1.0$ & 0.51 \\
Qwen3-4B / OntoNotes & 89.0 (88.2 / 89.8) & 84.6 (81.9 / 87.5) & $-4.4$ & 7.92 \\
Qwen3.5-4B / OntoNotes & 87.5 (86.8 / 88.2) & 81.5 (78.3 / 84.9) & $-6.0$ & 11.26 \\
Llama-3.1-8B / OntoNotes & 89.6 (88.7 / 90.5) & 85.0 (82.2 / 88.0) & $-4.6$ & 8.32 \\
Gemma-3-4B / OntoNotes & 88.3 (88.0 / 88.7) & 82.6 (80.1 / 85.4) & $-5.7$ & 9.02 \\
Qwen3-4B / MedMentions & 65.9 (66.9 / 65.0) & 57.8 (53.7 / 62.7) & $-8.1$ & 51.78 \\
Qwen3.5-4B / MedMentions & 64.6 (65.4 / 63.8) & 55.3 (49.8 / 62.2) & $-9.3$ & 76.51 \\
Llama-3.1-8B / MedMentions & 65.3 (66.8 / 63.9) & 59.6 (56.6 / 63.1) & $-5.7$ & 44.78 \\
Gemma-3-4B / MedMentions & 64.7 (66.3 / 63.1) & 54.7 (49.9 / 60.5) & $-10.0$ & 70.19 \\
\bottomrule
\end{tabular}
\end{adjustbox}
\caption{CRF decoding versus per-probe argmax (test, full depth): F1 (precision / recall) and invalid BIO transitions per 1,000 probes under argmax.}
\label{crf}
\end{table*}

\begin{table*}[!t]
\centering
\small
\begin{adjustbox}{max width=\textwidth}
\begin{tabular}{lccc}
\toprule
Setting & PDP-L & Causal PDP & $\Delta$ [95\% CI]\\
\midrule
Qwen3-4B / ACE05 & 69.6 & 65.2 & $+4.4$ [$+1.8$, $+7.0$]\\
Llama-3.1-8B / ACE05 & 67.4 & 65.6 & $+1.8$ [$-0.9$, $+4.6$]\\
Gemma-3-4B / ACE05 & 67.8 & 64.2 & $+3.6$ [$+1.1$, $+6.4$] \\
Qwen3-4B / OntoNotes & 89.0 & 81.2 & $+7.8$ [$+6.3$, $+9.5$] \\
Llama-3.1-8B / OntoNotes & 89.6 & 81.2 & $+8.4$ [$+6.7$, $+10.1$]\\
Gemma-3-4B / OntoNotes & 88.3 & 81.1 & $+7.2$ [$+5.6$, $+8.9$]\\
Qwen3-4B / MedMentions & 65.9 & 59.0 & $+6.9$ [$+5.5$, $+8.2$]\\
Llama-3.1-8B / MedMentions & 65.3 & 58.6 & $+6.7$ [$+5.4$, $+8.0$]\\
Gemma-3-4B / MedMentions & 64.7 & 59.7 & $+5.0$ [$+3.8$, $+6.3$]\\
\bottomrule
\end{tabular}
\end{adjustbox}
\caption{PDP-L versus Causal PDP (test F1).}
\label{right}
\end{table*}

\begin{table*}[!t]
\centering
\footnotesize
\begin{adjustbox}{max width=\textwidth}
\begin{tabular}{lccccc}
\toprule
Setting & With & Without & $\Delta$ [95\% CI] & EE with & EE without \\
\midrule
Qwen3-4B / ACE05 & 69.6 & 68.7 & $-0.9$ [$-2.9$, $+1.1$] & 67.2 / 3.5 & 8.4 / 8.5 \\
Qwen3.5-4B / ACE05 & 68.2 & 68.0 & $-0.2$ [$-2.2$, $+1.9$] & 67.4 / 3.6 & 23.5 / 14.0 \\
Llama-3.1-8B / ACE05 & 67.4 & 67.7 & $+0.3$ [$-1.8$, $+2.4$] & 64.9 / 3.4 & 0.0 / 3.0 \\
Gemma-3-4B / ACE05 & 67.8 & 67.0 & $-0.8$ [$-3.0$, $+1.5$] & 64.4 / 3.5 & 1.2 / 7.6 \\
Qwen3-4B / OntoNotes & 89.0 & 89.0 & $-0.0$ [$-0.9$, $+1.0$] & 87.5 / 4.8 & 24.0 / 14.6 \\
Qwen3.5-4B / OntoNotes & 87.5 & 88.0 & $+0.5$ [$-0.7$, $+1.7$] & 86.2 / 5.6 & 56.7 / 13.4 \\
Llama-3.1-8B / OntoNotes & 89.6 & 89.4 & $-0.2$ [$-1.3$, $+1.0$] & 87.3 / 4.1 & 55.6 / 3.7 \\
Gemma-3-4B / OntoNotes & 88.3 & 88.7 & $+0.3$ [$-0.9$, $+1.4$] & 87.0 / 4.8 & 0.2 / 3.5 \\
Qwen3-4B / MedMentions & 65.9 & 64.6 & $-1.3$ [$-2.4$, $-0.1$] & 64.4 / 11.3 & 32.1 / 14.9 \\
Qwen3.5-4B / MedMentions & 64.6 & 64.0 & $-0.6$ [$-1.6$, $+0.3$] & 64.2 / 12.3 & 44.8 / 17.5 \\
Llama-3.1-8B / MedMentions & 65.3 & 65.4 & $+0.1$ [$-1.0$, $+1.1$] & 64.9 / 10.0 & 40.7 / 13.7 \\
Gemma-3-4B / MedMentions & 64.7 & 64.0 & $-0.8$ [$-1.7$, $+0.3$] & 64.8 / 12.8 & 26.6 / 10.3 \\
\bottomrule
\end{tabular}
\end{adjustbox}
\caption{Intermediate exit losses: full-depth test F1 with and without (mean $\Delta$ $-0.29$, Wilcoxon $p=0.15$), and early exit (EE) at $\tau=0.99$ as F1 / average depth.}
\label{noexit}
\end{table*}

\begin{table*}[!p]
\begin{minipage}[t][0.95\textheight][t]{\textwidth}
\centering
\small
\begin{adjustbox}{max width=0.8\textwidth}
\begin{tabular}{lccccc}
\toprule
Benchmark & 0--20\% & 20--40\% & 40--60\% & 60--80\% & 80--100\% \\
\midrule
ACE05 & $+11.4$ & $+1.9$ & $+1.0$ & $+3.1$ & $+1.1$ \\
OntoNotes & $+11.9$ & $+8.5$ & $+6.1$ & $+7.1$ & $+4.1$ \\
MedMentions & $+9.6$ & $+6.5$ & $+5.3$ & $+4.5$ & $+4.8$ \\
\midrule
Mean & $+10.9$ & $+5.6$ & $+4.1$ & $+4.9$ & $+3.3$ \\
\bottomrule
\end{tabular}
\end{adjustbox}
\caption{F1 gain of PDP-L over Causal PDP by the relative position of the mention start in the sentence (mean over the three standard-attention models).}
\label{position}
\end{minipage}
\end{table*}

\end{document}